\documentclass[10pt,twocolumn,letterpaper]{article}
\usepackage[pagenumbers]{cvpr}       %

\usepackage[T1]{fontenc}

\usepackage{multirow}
\usepackage{threeparttable}
\usepackage{pifont}
\usepackage{indentfirst}

\makeatletter
\renewcommand{\cvprsubsection}{\@startsection{subsection}{2}{\z@}%
    {-6pt plus -1pt minus -1pt}{3pt}{\elvbf}}
\renewcommand{\cvprsubsubsection}{\@startsection{subsubsection}{3}{\z@}%
    {-4pt plus -1pt minus -1pt}{2pt}{\tenbf}}
\renewcommand{\paragraph}{\@startsection{paragraph}{4}{\z@}%
    {6pt}{-1em}{\normalfont\normalsize\bfseries}}
\renewcommand{\subparagraph}{\@startsection{subparagraph}{5}{\parindent}%
    {4pt}{-1em}{\normalfont\normalsize\bfseries}}
\makeatother

\appto\normalsize{%
    \setlength{\abovedisplayskip}{5pt plus 1pt minus 1pt}%
    \setlength{\belowdisplayskip}{5pt plus 1pt minus 1pt}%
    \setlength{\abovedisplayshortskip}{0pt plus 1pt}%
    \setlength{\belowdisplayshortskip}{3pt plus 1pt minus 1pt}%
}
\AtBeginDocument{\normalsize}

\definecolor{cvprblue}{rgb}{0.21,0.49,0.74}
\usepackage[breaklinks,colorlinks,allcolors=cvprblue]{hyperref}

\title{RT-B: Bidirectional Neural Video Compression Towards Real-Time Decoding}
\author{Hui Xiang\qquad Li Li\qquad Dong Liu \\
University of Science and Technology of China\\
{\tt\small xh0603@mail.ustc.edu.cn, \{lil1, dongeliu\}@ustc.edu.cn}
}

\begin{document}
\maketitle

\begin{abstract}
Recent advances in neural video compression (NVC) have enabled real-time operation in low-delay settings, but efficient random-access (RA) coding remains challenging. Longer reference intervals introduce large inter-frame displacements that existing NVC flow estimators can struggle to capture accurately, while dense motion representations incur substantial decoding overhead. Conventional codecs pair sophisticated encoder-side motion search with block-level vectors, suggesting that accurate motion guidance need not require a dense representation. Inspired by this principle, we propose RT-B, a bidirectional neural video codec that combines accurate encoder-side motion estimation with motion coding on a coarse spatial grid. At the encoder, point tracking exploits intermediate frames to improve long-range alignment, while an ensemble of trackers and a pairwise flow estimator provide complementary motion candidates. Native-pool fusion selects reliable vectors directly from their native grids, retaining accurate motion guidance on the coarse grid while reducing motion decoding complexity. Evaluated on 1080p datasets using complete bitstreams, RT-B achieves an average BD-rate of \(-2.74\%\) relative to VTM-17.0 RA at matched YUV-PSNR, with a decoding throughput of 57.68~FPS and an inter-frame decoding complexity of 224.4~kMACs/pixel. The code is available at \href{https://github.com/ihuixiang/RT-B}{\textnormal{https://github.com/ihuixiang/RT-B}}.
\end{abstract}

\section{Introduction}

Neural video compression (NVC) has advanced through learned prediction~\cite{dvc,fvc,guo2023envc} and temporal representation modeling~\cite{mentzer2022vct,lu2024dhvc,tang2026nvc1b}.
Recent codecs outperform the VVC reference software~\cite{h.266} under low-delay configurations~\cite{dc,li2024neural,tang2025neural,jia2025towards}.
For random-access (RA) coding, hierarchical bidirectional prediction exploits both past and future reconstructed references~\cite{yang2020hlvc,chen2024bcanf,sheng2025dcvcb}.
RA supports applications such as video-on-demand~\cite{zhai2025llbvc}, where offline encoding can be amortized across repeated playbacks.
This setting motivates an asymmetric design that invests more computation at the encoder to support efficient decoding.

\begin{figure*}[t]
    \centering
    \includegraphics[width=\textwidth]{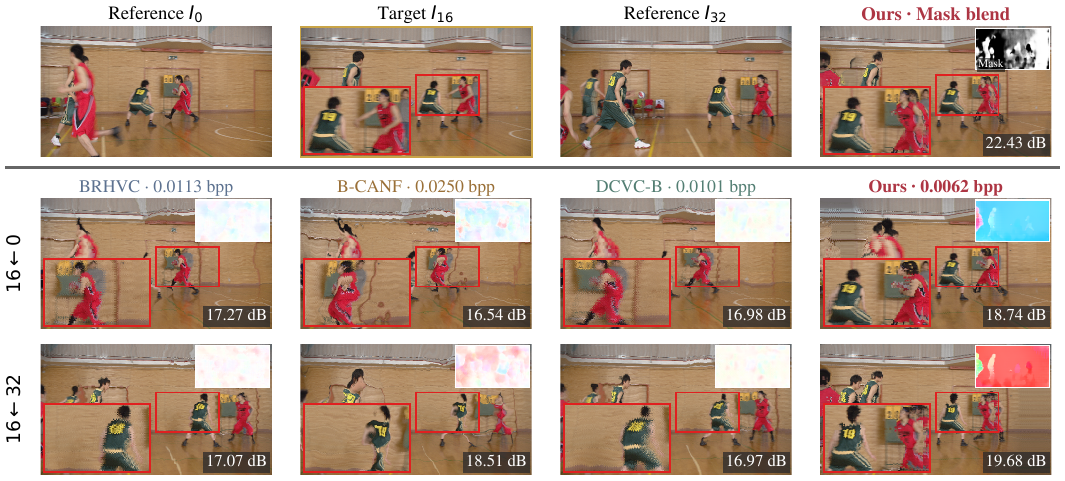}
    \caption{\textbf{Long-range motion compensation on BasketballDrive.}
    \emph{Top:} reference $I_0$, target $I_{16}$, reference $I_{32}$, and our blended prediction (mask inset: white favors $I_0$, black favors $I_{32}$).
    \emph{Below:} references warped to $I_{16}$ using decoded flows $16\!\to\!0$ and $16\!\to\!32$ from BRHVC~\cite{liu2025brhvc}, B-CANF~\cite{chen2024bcanf}, DCVC-B~\cite{sheng2025dcvcb}, and Ours.
    Lower-left insets magnify the same red-box region; upper-right flow insets share a color scale.
    Our $H/8\times W/8$ flows achieve higher prediction PSNR at a lower motion bitrate than the displayed baselines; mask blending further improves prediction.
    Labels report full-frame RGB prediction PSNR and motion bpp (including our mask).
    All predictions use actual motion bitstreams and pristine references without enhancement; our encoder uses intermediate frames.}
    \label{fig:decoded_motion}
\end{figure*}

RA prediction also presents a different motion regime from low-delay coding.
At coarse temporal levels, references can be many frames away, increasing inter-frame displacement and making reliable alignment more difficult~\cite{zhai2025llbvc}.
Bidirectional codecs improve prediction through richer temporal contexts and adaptive reference fusion~\cite{sheng2025dcvcb,jiang2025biecvc,liu2025brhvc}.
However, processing high-resolution motion fields adds decoder computation~\cite{qiu2026lrvc}.
Efficient low-delay codecs can avoid explicit motion modules through implicit temporal modeling~\cite{jia2025towards}.
For RA coding, explicit motion guidance can provide more accurate alignment under large displacements than implicit temporal modeling.
The challenge is therefore to retain accurate long-range alignment while keeping motion processing lightweight.

Motion accuracy and spatial resolution serve different purposes.
A coarse motion grid reduces the number of vectors but does not restrict their displacement range: a block can still be matched to a distant region.
Conventional block-based compensation~\cite{h.266} exploits this distinction.
It suggests that accurate motion guidance need not require a spatially dense field, provided that the retained vectors capture useful long-range correspondences.
We introduce RT-B, a bidirectional neural codec that combines accurate coarse motion with efficient conditional frame reconstruction.
Its motion branch reconstructs one vector per reference for each spatial block, reducing the spatial cost of motion synthesis.
Local refinement and conditional frame coding compensate for prediction errors left by the coarse representation.

VVC's block-matching search cannot be directly reused in RT-B: its motion-vector predictors and signaling costs~\cite{h.266} do not match our convolutional motion codec.
Minimizing blockwise matching error alone can produce spatially inconsistent vectors in ambiguous regions, potentially increasing motion bitrate, while large search ranges raise encoder cost.
These limitations motivate restricting block selection to learned motion candidates.
Pairwise flow estimators used in neural codecs~\cite{dvc,dcvc,yilmaz2022lhbdc,chen2024bcanf} provide such candidates, but their reliability varies across scenes, as illustrated by the large-displacement failures in Fig.~\ref{fig:teacher_failure_cases}.
We therefore complement pairwise flow with point tracking, which supplies intermediate-frame evidence unavailable to two-frame matching.
We combine the pairwise optical-flow estimator WAFT-v2~\cite{wang2026waft} with AllTracker~\cite{harley2025alltracker} and CoWTracker~\cite{lai2026cowtracker} at different input resolutions to obtain complementary candidates for large displacements and fine detail.
Our \emph{native-pool fusion} selects a vector for each coarse cell directly from the estimators' native grids according to block warping quality.
This learned candidate pool supplies an implicit motion prior, constraining block selection to estimated flows and trajectories.
The estimators remain at the encoder, so this richer temporal evidence introduces no tracking computation into decoding.
After motion decoding, \emph{learnable decoder-side motion vector refinement (DMVR)} corrects local alignment errors without additional side information.
A decoded mask blends the aligned references into a prediction that conditions a DCVC-RT-based frame codec~\cite{jia2025towards}.
Fig.~\ref{fig:decoded_motion} illustrates how the decoded coarse flows align large displacements and how reference blending further improves prediction.
Together, these components let the frame codec focus on reconstructing details from an already aligned prediction.

Accurate alignment must also translate into compression gains: lower warping error alone need not improve rate--distortion (RD) performance~\cite{tang2024offline}.
We use staged training to establish coherent motion before adapting it to the codec's RD objective.
Consistency-based initialization preserves the fused guidance, and the frame codec learns to exploit it with motion fixed.
Subsequent motion refinement through the frozen frame codec and joint inter-frame fine-tuning optimize the guidance for compression.

Our contributions are summarized as follows:

\begin{itemize}
    \item We show that a coarse motion representation can support high-quality
    prediction for RA neural video coding, and develop RT-B for efficient
    bidirectional decoding, combining accurate motion on a coarse spatial grid
    with conditional frame reconstruction.

    \item We propose native-pool fusion, which selects per-cell vectors directly
    from the native grids of point trackers and a pairwise flow estimator to
    improve long-range alignment. A learnable DMVR further refines decoded
    motion without additional side information.

    \item We stabilize motion learning under large displacements through consistency-based initialization, RD refinement with a frozen main codec, and joint inter-frame codec fine-tuning.

    \item On 1080p datasets, RT-B achieves $-2.74\%$ average YUV-PSNR BD-rate versus VTM-17.0 RA using complete encoded bitstreams.{} RT-B decodes at 57.68~FPS with an inter-frame complexity of 224.4~kMACs/pixel.
\end{itemize}

\section{Related Work}
\label{sec:related-work}

\paragraph{Neural image and video compression.}
Early neural image codecs learn transforms and recurrent representations under rate--distortion objectives~\cite{balle2017image,theis2017compressive,toderici2017recurrent,rippel2017adaptive}.
Subsequent work improves transforms with attention~\cite{cheng2020image,chen2021nlaic,zhu2022transformer,zou2022stf,liu2023lictcm}, frequency decompositions~\cite{ma2022wavelet,li2024ftic,fu2024weconvene}, and state-space modeling~\cite{qin2024mambavc}.
Entropy models exploit hyperpriors~\cite{balle2018hyperprior}, spatial and channel dependencies~\cite{minnen2018joint,minnen2020channel,he2021checkerboard,he2022elic}, and broader contextual information~\cite{qian2022entroformer,jiang2025mlicpp,li2024groupedmixer,kim2024diversify,li2025hpcm}.
Other work addresses quantization and latent distributions~\cite{guo2021soft,zhang2023quantization,zhang2025ggm} and practical coding~\cite{mentzer2023m2t,wang2024asymllic,zhang2025switchable,zhang2024online,li2024deviation,guo2022jpeg}.
For video compression, early methods learn motion and residual coding~\cite{dvc,dvc_pro,res_1,res_2,res_4}, followed by improved motion compensation~\cite{agustsson2020scale,lin2020mlvc,hu2020rafc,fvc,hu2023fvc,guo2023envc,hu2022coarse,jiang2024lvclgmc} and prediction adaptation~\cite{ssd,sheng2025prqa}.
Conditional codecs learn to exploit reference information~\cite{cond_1,cond_2,dcvc,tcm,hem,dc,ho2022canf}, with advances in context modeling~\cite{li2024neural,jiang2025ecvc,Bian_2025_CVPR,tang2025neural,zhang2025flavc,chen2024maskcrt,HyTIP,zhai2024hlgc}, coding structure, and model capacity~\cite{sheng2024vnvc,tang2026neural,xiang2026ui2c,tang2026nvc1b}.
Alternative frameworks use hierarchical latents and transformers~\cite{yang2021havc,lu2024dhvc,mentzer2022vct}, implicit video representations~\cite{chen2021nerv,li2022nerv,chen2023hnerv,zhao2023dnerv,nvrc2024,gao2025givic}, or entropy-constrained Gaussians~\cite{liu2025an}.
Hierarchical bidirectional methods~\cite{yang2020hlvc,yilmaz2022lhbdc,chen2024bcanf,alexandre2023tlzmc,sheng2025dcvcb,kirillov2024longgop,ye2026hrnvc} exploit past and future references.
BiECVC~\cite{jiang2025biecvc} and BRHVC~\cite{liu2025brhvc} further improve reference utilization through context gating and motion-guided context fusion, respectively.

\paragraph{Efficient motion modeling.}
Efficient codecs employ flow subsampling~\cite{yilmaz2022lhbdc}, block-based compensation~\cite{vanrozendaal2024mobilenvc}, flexible-rate coding~\cite{res_3}, low-resolution representations~\cite{qiu2026lrvc}, or implicit temporal modeling~\cite{jia2025towards}.
For motion estimation, L-LBVC~\cite{zhai2025llbvc} accumulates local flows to handle long-range motion.
WAFT~\cite{wang2026waft} estimates pairwise flow, while AllTracker~\cite{harley2025alltracker} and CoWTracker~\cite{lai2026cowtracker} exploit intermediate frames for dense tracking.
Tang et al.~\cite{tang2024offline} adapt flow to compression through offline estimator fine-tuning and online latent optimization.
We combine native-grid motion selection with consistency-based initialization and RD refinement through a frozen main codec.
Our independent coarse flow and mask branch enables advance and cross-frame parallel decoding without reconstructed references or main-codec features, while supplying a single aligned prediction to a low-delay codec.

\section{Method}
\label{sec:method}
\raggedbottom

\subsection{Overview}
\label{sec:method_overview}

\begin{figure*}[t]
    \centering
    \includegraphics[width=\textwidth]{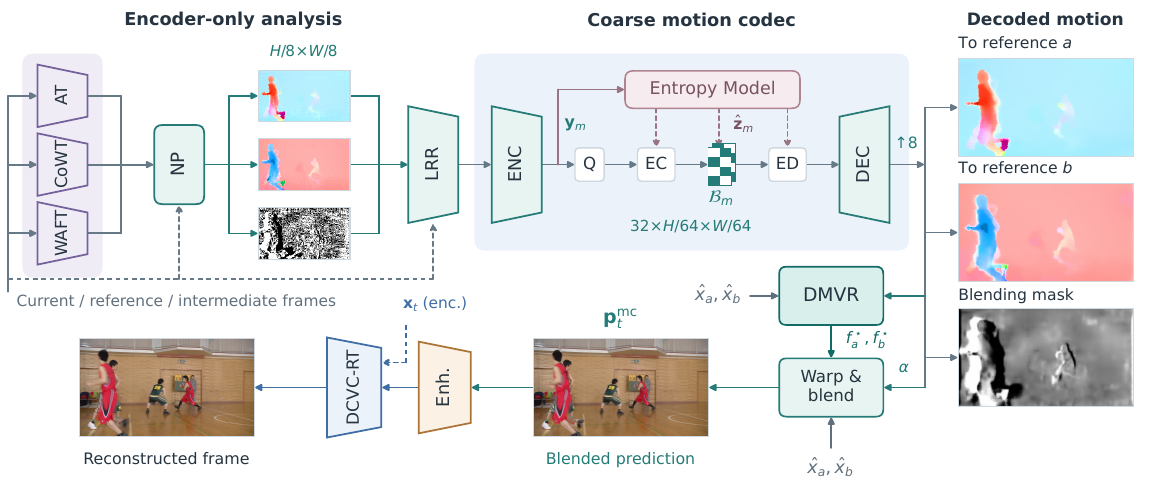}
    \caption{\textbf{Overview of RT-B.}
    Encoder-only estimators and native-pool fusion produce coarse motion;
    decoded flows are refined by DMVR to form the frame-codec prediction.
    AT/CoWT/WAFT: AllTracker/CoWTracker/WAFT-v2; NP: native-pool fusion;
    LRR: low-resolution refinement; Enh.: prediction enhancement;
    ENC/DEC: analysis/synthesis; Q: quantization; EC/ED: entropy coding;
    $\mathcal B_m$: motion payload.}
    \label{fig:method_overview}
\end{figure*}

Fig.~\ref{fig:method_overview} shows RT-B with separate motion and frame payloads.
At the encoder, native-pool fusion and refinement produce coarse flows and a blending mask for joint motion coding.
The motion payload is decoded independently of reconstructed references, after which DMVR, reference blending, and prediction enhancement form the conditioning input to an unmodified DCVC-RT frame codec~\cite{jia2025towards}.
Frames follow a dyadic hierarchy, with each midpoint coded from its reconstructed endpoints; the encoder mirrors the decoding path to maintain consistent predictions.

\subsection{Native-Pool Motion Fusion}
\label{sec:native_pool}

To obtain complementary motion candidates across spatial scales, we run frozen pretrained WAFT-v2~\cite{wang2026waft}, AllTracker~\cite{harley2025alltracker}, and CoWTracker~\cite{lai2026cowtracker} on full-, half-, and quarter-resolution inputs, respectively.
Full-resolution inputs retain fine detail, while downsampling reduces displacement magnitudes in pixel coordinates.
The trackers also exploit intermediate frames between the current frame and each reference, complementing pairwise WAFT-v2 estimates.

For each coarse cell $u$ covering an $s\times s$ image block $B_u$ ($s=8$), we pool all native flow samples from estimator grids indexed by $j$, with strides $d_j\in\{1,2,4\}$, yielding $64+16+4=84$ candidates per reference.
Scaling each native vector by $d_j/s$ expresses the candidate pool $\mathcal C_r(u)$ in coarse-grid units.
For each reference $r\in\{a,b\}$, we select the initial flow $F_r^0(u)$ by minimizing blockwise RGB warping error:
\begin{equation}
    F_r^0(u)=\underset{v\in\mathcal C_r(u)}{\operatorname{arg\,min}}
    \sum_{q\in B_u}\left\|x_t(q)-\hat x_r(q+sv)\right\|_1.
    \label{eq:pool_selection}
\end{equation}
Here, $v$ is a two-component candidate vector, $q$ indexes full-resolution pixels, and $\|\cdot\|_1$ sums absolute RGB differences.
Selection preserves native vectors without flow-grid interpolation or fixed-position subsampling; only the selected fields are coded.

The selected flows yield initial warps $w_r^0=\mathcal W(\hat x_r,\mathcal U_s(F_r^0))$, where $\mathcal U_s(F)=s\,\operatorname{NN}_s(F)$ combines $s$-fold nearest-neighbor upsampling $\operatorname{NN}_s$ with displacement scaling, and $\mathcal W$ denotes bilinear warping with current-to-reference displacements and border replication.
The initial mask $M^0(u)$ is one if reference $a$ has no larger per-pixel RGB $L_1$ error than $b$ at more than half the block's pixels, and zero otherwise.

\subsection{Independent Coarse Motion Coding}
\label{sec:motion_coding}

\paragraph{Encoder-side refinement.}
Encoder-only residual networks $\mathcal R_r$ and $\mathcal R_M$ refine native-pool flows and the mask, yielding fields $\widetilde F_r$ and $\widetilde M$:
\begin{align}
    \widetilde F_r&=F_r^0+\mathcal R_r(F_r^0,w_r^0,x_t),
    \label{eq:flow_refinement}\\
    \widetilde M&=\operatorname{clip}_{[0,1]}\!\left[
        M^0+\mathcal R_M(M^0,\widetilde w_a,\widetilde w_b,x_t)
    \right],
    \label{eq:mask_refinement}
\end{align}
where $\widetilde w_r=\mathcal W(\hat x_r,\mathcal U_s(\widetilde F_r))$ recomputes the reference warp and $\operatorname{clip}_{[0,1]}$ clamps mask values to $[0,1]$.
Each flow refiner combines coarse flow with image features downsampled by three stride-two residual blocks in a width-32 network.
All refiners use zero-initialized output projections to preserve the initial fields.

\paragraph{Joint flow and mask compression.}
The five-channel tensor $[\widetilde F_a,\widetilde F_b,\widetilde M]$ (channel concatenation) is mapped by factor-four pixel unshuffle, depthwise blocks, and a stride-two projection to a 32-channel latent $y_m$ at $H/64\times W/64$.
Hyper-analysis produces a 32-channel hyperlatent $z_m$ at $H/256\times W/256$, with padding as needed.
The quantized $\hat y_m$ is entropy-coded with a hyperprior and four-step spatial prior; quantized $\hat z_m$ is also transmitted.

Synthesis recovers coarse flows $\hat F_a,\hat F_b$ and reference-specific logits $\ell_a,\ell_b$, giving the soft blending mask
\begin{equation}
    \hat M=\frac{\exp(\ell_a)}{\exp(\ell_a)+\exp(\ell_b)}.
    \label{eq:decoded_mask}
\end{equation}
Learned motion synthesis operates at or below $H/8\times W/8$ resolution.
Neither synthesis nor entropy decoding uses reconstructed references or main-codec features, enabling motion decoding before reference reconstruction and in parallel across frames.

\subsection{Learnable DMVR and Frame Coding}
\label{sec:conditional_coding}
\label{sec:dmvr}

\paragraph{Decoder-side alignment cues.}
Coarse representation and motion quantization can leave local alignment errors after motion decoding.
We first restore full-resolution flows $f_r=\mathcal U_s(\hat F_r)$ and a blending mask $\alpha=\mathcal G_s(\hat M)$.
Here, $\mathcal G_s$ applies nearest-neighbor upsampling followed by normalized separable Gaussian smoothing with standard deviation $s/2$ and radius $s$.
Initial reference warps $w_r=\mathcal W(\hat x_r,f_r)$ provide image cues for learnable DMVR.

Let $\mathcal P_2$ denote factor-two pixel unshuffle and $\mathcal A_2$ denote $2\times2$ average pooling with stride two.
The refiner receives the half-resolution feature tensor
\begin{equation}
\begin{split}
    h=\operatorname{concat}\big(&\mathcal P_2([w_a,w_b,w_a-w_b]),\\
        &\mathcal A_2([f_a,f_b]/\kappa),\ \mathcal A_2(\alpha),\\
        &\mathcal A_2(4\alpha(1-\alpha))\big),
\end{split}
\label{eq:dmvr_inputs}
\end{equation}
where $\kappa=64$ normalizes flow magnitudes and $\operatorname{concat}$ concatenates features along channels.
Pixel packing retains all image samples in 36 channels; the pooled flows, mask, and blending ambiguity $4\alpha(1-\alpha)$ supply six more channels.
All 42 input channels are derived from decoded information.

\paragraph{Bounded independent flow corrections.}
A width-32 network with three depthwise residual blocks maps $h$ to four residual channels and two gating channels.
After bilinear upsampling to full resolution, let $d_r$ and $g_r$ denote the two-channel residual and per-pixel scalar gate logit for reference $r$.
The correction $\Delta f_r$ yields the refined flow
\begin{equation}
    f_r^\star=f_r+\Delta f_r,\qquad
    \Delta f_r=\delta_{\max}\tanh(d_r)\odot\sigma(g_r),
    \label{eq:dmvr_correction}
\end{equation}
where $\sigma$ is the sigmoid function and $\odot$ denotes elementwise multiplication with channel broadcasting.
We set $\delta_{\max}=2$ full-resolution pixels, bounding each displacement component.
The two references have independent corrections and spatial gates, allowing asymmetric adjustment of their local alignment.
The residual head is zero-initialized, so introducing DMVR initially preserves the decoded flows.

The corrected flows resample the reconstructed references to form the motion-compensated prediction $p_t^{\mathrm{mc}}$:
\begin{equation}
\begin{split}
    p_t^{\mathrm{mc}}={}&\alpha\odot\mathcal W(\hat x_a,f_a^\star)\\
        &+(1-\alpha)\odot\mathcal W(\hat x_b,f_b^\star).
\end{split}
\label{eq:prediction}
\end{equation}
DMVR requires no additional side information and receives training gradients through this prediction.
It runs once reconstructed references are available, preserving the independence of motion payload decoding.

\paragraph{Prediction enhancement and frame coding.}
A prediction enhancement network packs $p_t^{\mathrm{mc}}$ into 12 channels at half spatial resolution.
A U-Net with initial width 32 and four downsampling/upsampling stages predicts a packed residual, which is unpacked and added to $p_t^{\mathrm{mc}}$.
Clipping to $[0,1]$ yields the enhanced prediction $p_t$.

The DCVC-RT-based main codec~\cite{jia2025towards} converts $p_t$ to YCbCr and extracts temporal contexts from its factor-eight pixel-unshuffled representation.
These contexts condition frame analysis, synthesis, and entropy modeling, allowing the codec to correct remaining prediction errors implicitly.
The 128-channel frame latent at $H/16\times W/16$ is coded with a hyperprior, a prediction-derived temporal prior, and a two-step spatial prior.
The reconstructed frame $\hat x_t$ becomes a reference for subsequent levels of the hierarchy.
The motion payload, including its hyperlatent, contributes rate $R_m$ in bits per source pixel.

\subsection{Consistency-Based RD Training}
\label{sec:training}

Direct RD training can destabilize motion learning when the main codec has not yet learned to exploit the decoded predictions.
We therefore establish consistent coarse alignment before introducing RD feedback, then adapt DMVR and the inter-frame codec jointly.
Table~\ref{tab:training_stages} summarizes the trainable modules in each phase.
Motion groups the encoder-side refiners, motion transforms, and motion entropy model;
Enh. and Main denote prediction enhancement and the conditional frame codec.

\paragraph{Consistency-based initialization.}
We first train the motion branch to preserve the unrefined native-pool outputs.
Flow consistency uses coarse-grid $L_1$ error,
\begin{equation}
    D_F=\frac12\sum_{r\in\{a,b\}}
        \operatorname{mean}|\hat F_r-F_r^0|.
    \label{eq:consistency}
\end{equation}
Here, $\operatorname{mean}$ averages over coarse-grid positions and the two flow channels.
Mask consistency uses cross-entropy $D_M$ on $(\ell_a,\ell_b)$ with target $1-M^0$.
With DMVR absent ($f_r^\star=f_r$), the coarse-flow prediction also receives RGB supervision $D_{\mathrm{mc}}=\operatorname{MSE}(p_t^{\mathrm{mc}},x_t)$.
The initialization objective is
\begin{equation}
    \mathcal L_{\mathrm{init}}=\beta R_m+\gamma_FD_F
        +\gamma_MD_M+\gamma_{\mathrm{mc}}D_{\mathrm{mc}},
    \label{eq:initialization_loss}
\end{equation}
where $\beta$, $\gamma_F$, $\gamma_M$, and $\gamma_{\mathrm{mc}}$ weight the motion-rate, flow, mask, and RGB terms, respectively.
Training begins with $\beta=0$ before enabling motion-rate regularization; all native-pool targets are detached.

\paragraph{Codec stabilization and motion RD refinement.}
We next freeze the motion branch and train prediction enhancement and the main codec for RD optimization.
Once this conditional reconstruction path stabilizes, we freeze the main codec and optimize the flow/mask refiners, motion transforms, entropy model, and prediction enhancement.
Gradients pass through the fixed main codec to its prediction input, adapting motion to both coding rates and final reconstruction quality.
The initialization losses are removed during RD training.

\paragraph{DMVR warm-up and joint fine-tuning.}
We introduce DMVR into the trained codec and first optimize only its parameters while keeping the remaining modules fixed.
We then jointly fine-tune DMVR, the motion branch, prediction enhancement, and the main codec.
This final phase allows local motion correction and conditional reconstruction to adapt together.
The pretrained motion estimators and intra-frame codec remain frozen throughout.

\begin{table}[t]
    \centering
    \caption{\textbf{Trainable modules across training stages.}
    Checkmarks indicate parameter updates.}
    \label{tab:training_stages}
    \small
    \setlength{\tabcolsep}{3pt}
    \begin{tabular*}{\linewidth}{@{\extracolsep{\fill}}lcccc@{}}
        \toprule
        Phase & Motion & DMVR & Enh. & Main \\
        \midrule
        Motion initialization & $\checkmark$ & -- & -- & -- \\
        Codec stabilization & -- & -- & $\checkmark$ & $\checkmark$ \\
        Motion RD refinement & $\checkmark$ & -- & $\checkmark$ & -- \\
        DMVR warm-up & -- & $\checkmark$ & -- & -- \\
        Joint fine-tuning & $\checkmark$ & $\checkmark$ & $\checkmark$ & $\checkmark$ \\
        \bottomrule
    \end{tabular*}
\end{table}

\section{Experiments}
\label{sec:experiments}

\begin{table*}[t]
    \centering
    \captionsetup{skip=6pt}
    \caption{\textbf{97-frame 1080p evaluation: YUV-PSNR BD-rate (\%) vs. VTM-17.0 RA and codec speed.}}
    \label{tab:bdrate}
    \small
    \setlength{\tabcolsep}{3pt}
    \begin{tabular*}{\linewidth}{@{\extracolsep{\fill}}lrrrrrrrr@{}}
\toprule
Method & HEVC-B & UVG & MCL-JCV & AOM A2 & USTC-TD & Average & Enc. fps & Dec. fps \\
\midrule
VTM-17.0 RA & 0.00 & 0.00 & 0.00 & 0.00 & 0.00 & 0.00 & 0.0027 & 7.01 \\
VTM-17.0 LDB & +52.29 & +50.51 & +47.98 & +40.38 & +29.15 & +44.06 & 0.0028 & 9.01 \\
DCVC-RT~\cite{jia2025towards} & +41.38 & +23.26 & +35.88 & +43.81 & +53.89 & +39.65 & 98.61 & 94.61 \\
DCVC-FM~\cite{li2024neural} & +27.99 & +14.83 & +27.29 & +33.11 & +48.30 & +30.30 & 1.58 & 2.08 \\
DCVC-DC (YUV)~\cite{dc} & +36.51 & +23.50 & +32.71 & +39.30 & +43.12 & +35.03 & 1.43 & 2.03 \\
DCVC-B~\cite{sheng2025dcvcb} & +35.54 & +43.89 & +47.54 & +51.86 & +59.06 & +47.58 & 0.74 & 1.01 \\
BRHVC~\cite{liu2025brhvc} & +23.42 & +25.43 & +25.89 & +27.97 & +48.30 & +30.20 & 0.53 & 0.79 \\
B-CANF~\cite{chen2024bcanf} & +97.46 & +98.16 & +116.58 & +103.18 & +167.57 & +116.59 & 0.04 & 0.05 \\
\midrule
\textbf{Ours} & +1.49 & $-$1.44 & +0.88 & $-$5.15 & $-$9.49 & $-$2.74 & 0.26 & 57.68 \\
\bottomrule
\end{tabular*}

    \par\vspace{2pt}
    \parbox{\linewidth}{\footnotesize\color{black}\raggedright
    ECVC~\cite{jiang2025ecvc} and BiECVC~\cite{jiang2025biecvc} report RGB results,
    and matched YUV420 evaluations under our protocol were not available.}
    \par
    \vspace{-2pt} %
\end{table*}

\begin{figure*}[t]
    \centering
    \vspace{-3pt}
    \captionsetup{skip=4pt}
    \includegraphics[width=\textwidth]{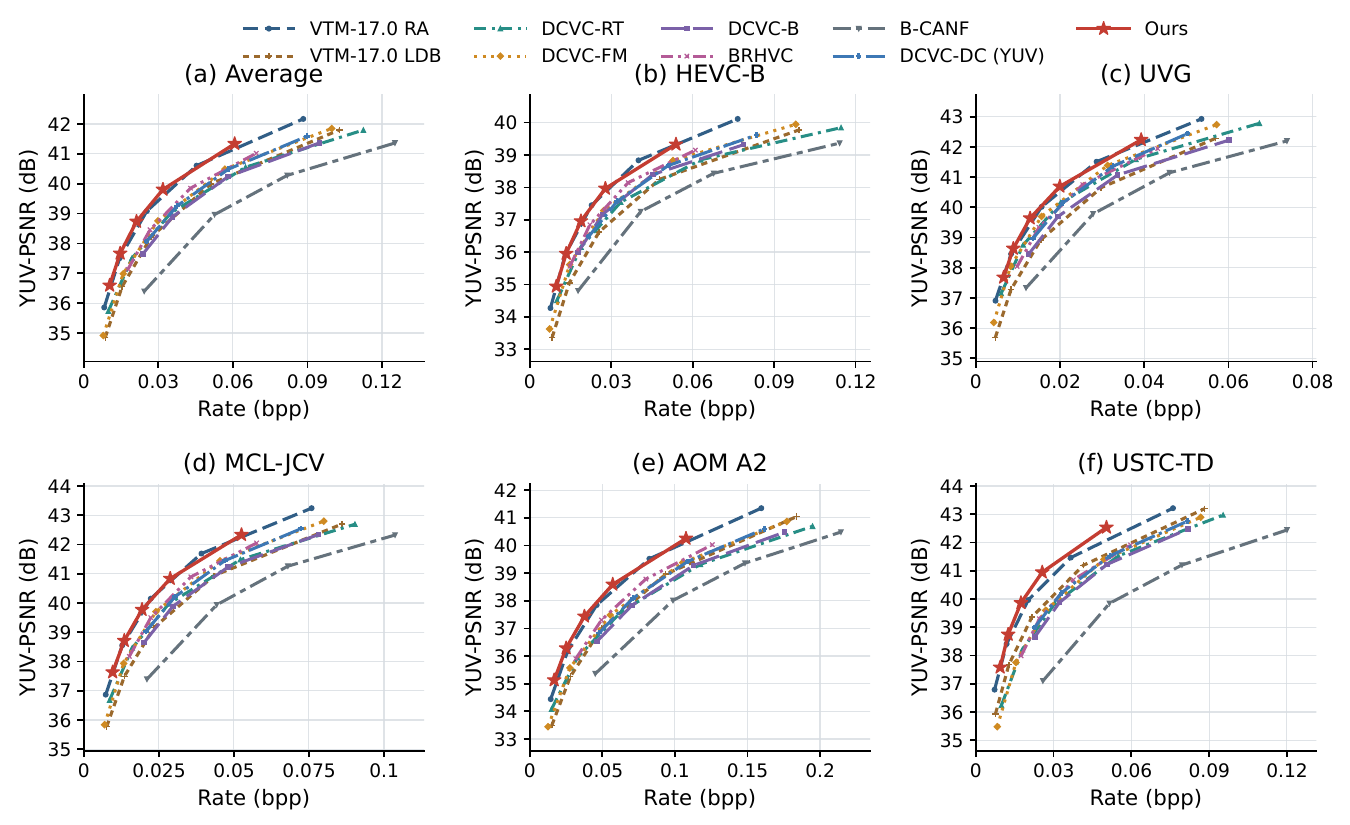}
    \caption{\textbf{RD results on HEVC-B, UVG, MCL-JCV, AOM A2, and USTC-TD{}.}}
    \label{fig:experiment_rd}
    \vspace{1pt} %
\end{figure*}

\begin{figure*}[t]
    \centering
    \includegraphics[width=\textwidth]{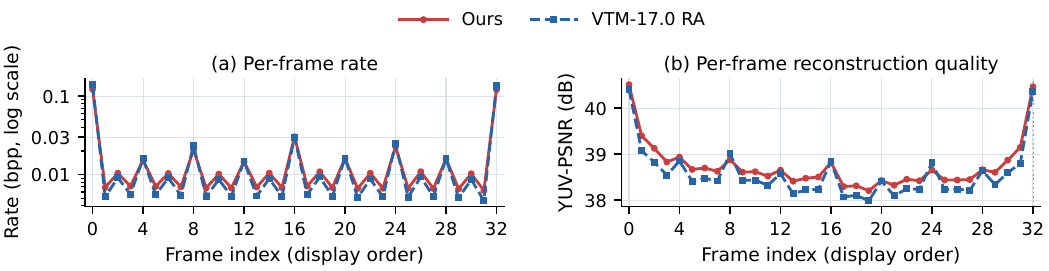}
    \caption{\textbf{Per-frame rate and quality on 33-frame MCL-JCV clips.}
    Curves average 30 sequences at close measured mean bitrates; frames 0 and 32 are intra anchors.
    RT-B includes headers (global header at frame 0).}
    \label{fig:gop_rd_mcl_jcv}
\end{figure*}

\begin{figure*}[t]
    \centering
    \includegraphics[width=\textwidth]{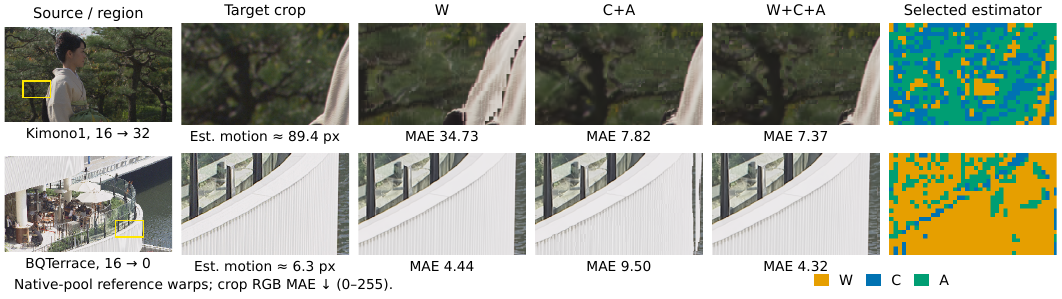}
    \caption{\textbf{Complementary motion candidates.}
    Native-pool warps share reconstructed references; colors identify the selected estimator.
    Displacements are estimated; MAE uses the source crop.}
    \label{fig:teacher_failure_cases}
\end{figure*}

\subsection{Settings}
\label{sec:implementation_details}

\begin{table}[t]
    \centering
    \caption{\textbf{Inter-frame decoder complexity at 1080p.}
    MACs are normalized by the source pixel count.}
    \label{tab:decoder_cost}
    \small
    \setlength{\tabcolsep}{5pt}
    \begin{tabular*}{\linewidth}{@{\extracolsep{\fill}}lrr@{}}
\toprule
Component & kMACs/pixel & Params. (M) \\
\midrule
Motion decompression & 14.197 & 14.741 \\
Learnable DMVR & 6.794 & 0.027 \\
Prediction enhancement & 20.347 & 4.503 \\
Main conditional codec & 183.045 & 18.539 \\
\midrule
Total & \textbf{224.382} & \textbf{37.810} \\
\bottomrule
\end{tabular*}

\end{table}

\begin{table*}[t]
    \centering
    \caption{\textbf{Estimator combinations, motion grids, and resampling.}}
    \label{tab:ablation_teachers}
    \footnotesize
    \setlength{\tabcolsep}{1.5pt}
    \begin{tabular*}{\linewidth}{@{\extracolsep{\fill}}lllrrrrrrrrr@{}}
\toprule
Estimators & Downsampling & Upsampling & \multicolumn{4}{c}{BD-rate (\%)} & \multicolumn{3}{c}{Selection (\%)} & Enc. & Dec. \\
 & & & HEVC-B & UVG & MCL-JCV & Avg. & W & C & A & ms/frame & ms/frame \\
\midrule
W & Native pool $8\times$ & Nearest Neighbor & +9.25 & +8.73 & +10.01 & +9.33 & 100.0 & 0.0 & 0.0 & 1877.2 & 16.9 \\
C & Native pool $8\times$ & Nearest Neighbor & +19.78 & +19.62 & +34.89 & +24.76 & 0.0 & 100.0 & 0.0 & 551.4 & 17.3 \\
A & Native pool $8\times$ & Nearest Neighbor & +14.89 & +10.21 & +22.47 & +15.86 & 0.0 & 0.0 & 100.0 & 1460.3 & 17.2 \\
W+C & Native pool $8\times$ & Nearest Neighbor & +4.27 & +4.79 & +4.13 & +4.40 & 68.2 & 31.8 & 0.0 & 2387.5 & 17.0 \\
W+A & Native pool $8\times$ & Nearest Neighbor & +2.69 & +3.12 & +14.46 & +6.76 & 57.9 & 0.0 & 42.1 & 3288.1 & 17.0 \\
C+A & Native pool $8\times$ & Nearest Neighbor & +13.52 & +4.34 & +12.81 & +10.22 & 0.0 & 33.2 & 66.8 & 1981.1 & 17.1 \\
\textbf{W+C+A} & Native pool $8\times$ & Nearest Neighbor & 0.00 & 0.00 & 0.00 & 0.00 & 44.7 & 25.7 & 29.6 & 3817.3 & 17.3 \\
\midrule
W+C+A & Native pool $4\times$ & Nearest Neighbor & +12.04 & +15.19 & +14.17 & +13.80 & 43.6 & 23.6 & 32.8 & 3785.0 & 18.9 \\
\midrule
W+C+A & Block mean $8\times$ & Nearest Neighbor & +7.08 & +5.78 & +6.61 & +6.49 & n/a & n/a & n/a & 3752.9 & 17.0 \\
W+C+A & Bilinear $8\times$ & Nearest Neighbor & +6.90 & +5.60 & +6.52 & +6.34 & n/a & n/a & n/a & 3753.2 & 17.1 \\
\midrule
W+C+A & Native pool $8\times$ & Bilinear & +11.81 & +14.99 & +10.71 & +12.50 & 43.9 & 26.4 & 29.8 & 3804.7 & 18.3 \\
W+C+A & Native pool $8\times$ & Bicubic & +12.61 & +17.74 & +11.75 & +14.03 & 43.9 & 26.3 & 29.8 & 3802.5 & 17.6 \\
\bottomrule
\end{tabular*}

\end{table*}

\begin{table*}[t]
    \centering
    \caption{\textbf{Training strategy, LRR, DMVR, and frame codec adaptation.}}
    \label{tab:ablations}
    \small
    \setlength{\tabcolsep}{4pt}
    \renewcommand{\arraystretch}{1.0}
    \begin{tabular*}{\linewidth}{@{\extracolsep{\fill}}lrrrrrr@{}}
\toprule
\textbf{Variant} & \textbf{HEVC-B} & \textbf{UVG} & \textbf{MCL-JCV} & \textbf{AOM A2} & \textbf{USTC-TD} & \textbf{Avg.} \\
\midrule
\textbf{Full model (anchor)} & 0.00 & 0.00 & 0.00 & 0.00 & 0.00 & 0.00 \\
No consistency init. & +15.32 & +17.51 & +14.63 & +12.15 & +17.22 & +15.37 \\
Direct end-to-end RD training & +21.23 & +25.74 & +23.19 & +28.61 & +22.54 & +24.26 \\
No LRR & +3.36 & +3.51 & +5.07 & +4.42 & +5.70 & +4.41 \\
No DMVR & +5.12 & +3.58 & +3.38 & +6.43 & +4.10 & +4.52 \\
Official RT, warped reference & +233.93 & +157.72 & +125.02 & +94.99 & +109.70 & +144.27 \\
\bottomrule
\end{tabular*}

\end{table*}

\paragraph{Datasets.}
We train RT-B on 24,386 video clips cropped from the original source
videos of Vimeo-90K~\cite{xue2019video}.
We evaluate HEVC-B~\cite{bossen2013ctc}, UVG~\cite{uvg}, MCL-JCV~\cite{mcl-jcv}, AOM CTC v2.0 A2~\cite{aomctcv2}, and USTC-TD~\cite{ustctd} (5, 7, 30, 22, and 10{} sequences).
USTC-TD uses its official 300-frame version.

\paragraph{Experimental settings.}
Training follows Sec.~\ref{sec:training}; weights are fixed across evaluation datasets.
RD evaluation uses native-resolution 8-bit YUV420 frames $0$--$96$ (10-bit sources truncated), with intra anchors at 0, 32, 64, and 96.
RT-B uses GOP32, five independently fine-tuned base quantization parameters (QPs), and DCVC-RT I-frames~\cite{jia2025towards}.
Baselines are VTM-17.0~\cite{h.266} RA (GOP32)/LDB (GOP8) at QPs $\{24,28,32,36,40\}$ and official pretrained DCVC-RT~\cite{jia2025towards}, DCVC-FM~\cite{li2024neural}, DCVC-DC (YUV)~\cite{dc}, DCVC-B~\cite{sheng2025dcvcb}, BRHVC~\cite{liu2025brhvc}, and B-CANF~\cite{chen2024bcanf}.
Baselines use intra period 32, low-delay DC/RT/FM, GOP32 bidirectional prediction, and BT.709 conversion for RGB codecs.
DCVC-DC uses its YUV420-PSNR image/video checkpoints at all four released rate anchors.
We report bpp and $6{:}1{:}1$-weighted YUV-PSNR, averaging frames then sequences.
RT-B and DCVC-RT use actual bitstream sizes, VTM uses coded frame bits, and the remaining baselines use official entropy estimates.
RT-B bitstreams include intra, motion, and residual rANS payloads plus 1442 header bytes per 97-frame clip; PSNR uses bit-exact reconstructions from independent decoding without source frames or motion estimators.
BD-rate vs. VTM-17.0 RA uses piecewise cubic Hermite interpolation of dataset-mean RD curves over overlapping quality ranges; averages require complete curves with equal dataset weights.
Neural models run on an NVIDIA A800 (FP16 for DCVC-RT, RT-B, and CoWTracker; FP32 otherwise).

\subsection{Performance}
\label{sec:rd_results}

Using complete bitstreams, RT-B achieves $-2.74\%$ average YUV-PSNR BD-rate versus VTM-17.0 RA, with dataset BD-rates from $-9.49\%$ to $+1.49\%${} (Fig.~\ref{fig:experiment_rd}, Table~\ref{tab:bdrate}).
RT-B achieves the lowest BD-rate among the evaluated neural codecs on every dataset.
It outperforms VTM-17.0 RA on UVG, AOM A2, and USTC-TD, with small penalties of
$+1.49\%$ and $+0.88\%$ on HEVC-B and MCL-JCV.
Fig.~\ref{fig:decoded_motion} shows that RT-B maintains accurate alignment
across 16-frame reference intervals despite large displacements, achieving
higher prediction PSNR with fewer motion bits than the displayed baselines.

\paragraph{High-rate performance and throughput.}
Although built on DCVC-RT, RT-B remains close to VTM-17.0 RA toward the
high-rate end of the evaluated range, where DCVC-RT exhibits a larger quality
gap (Fig.~\ref{fig:experiment_rd}).
This suggests that accurate optical flow on a coarse grid helps the fast
frame codec maintain compression efficiency across the tested rate range.
RT-B retains real-time decoding at 57.68~FPS, compared with
$94.61$~FPS for DCVC-RT.
Its 0.26~FPS encoding speed suits video-on-demand, where
encoding costs are amortized across repeated playbacks.

\paragraph{Within-GOP behavior.}
Fig.~\ref{fig:gop_rd_mcl_jcv} compares the per-frame rate and quality trajectories
on MCL-JCV at comparable average bitrates.
RT-B closely follows the quality variations of VTM-17.0 RA across temporal
levels, with slightly higher YUV-PSNR on most frames.
These results suggest that coarse optical-flow guidance supports effective
reference reuse, indicating RT-B's potential as a learned surrogate for
VTM-style hierarchical prediction.

\subsection{Computational Cost}
\label{sec:decoding_complexity}

At 1080p and batch size one, our inter-frame decoder requires 224.4~kMACs/pixel (Table~\ref{tab:decoder_cost}).
Motion decompression accounts for $6.3\%$ of these MACs, while the conditional frame codec
accounts for $81.6\%$, concentrating computation on frame reconstruction.
On HEVC-B, whole-codec encoding with WAFT-v2, AllTracker, or CoWTracker alone
takes $1.877$, $1.460$, or $0.551$~s/frame, respectively,
versus $3.817$~s/frame with all three (Table~\ref{tab:ablation_teachers}).

\begingroup
\makeatletter
\renewcommand{\paragraph}{\@startsection{paragraph}{4}{\z@}%
    {6pt}{-1em}{\normalfont\normalsize\bfseries}}
\makeatother

\subsection{Ablation Studies}
\label{sec:ablations}

We examine how motion accuracy, spatial resolution, and RD adaptation contribute
to efficient RA decoding.
Table~\ref{tab:ablation_teachers} covers HEVC-B, UVG, and MCL-JCV;
Table~\ref{tab:ablations} adds AOM A2 and USTC-TD.
Estimator combinations report maximum per-sequence BD-rate to expose failure cases that averages can obscure; other rows use
dataset-mean RD curves. Avg. weights datasets equally.

\paragraph{Benefits of tracker fusion.}
Trackers exploit intermediate frames for large-displacement alignment, but
may be less precise for small motion, where WAFT-v2 provides complementary
fine-detail cues.
After sufficient fine-tuning, we compare seven subsets of WAFT-v2 (W),
CoWTracker (C), and AllTracker (A).
Adding C or A to W lowers the mean worst-sequence BD-rate penalty
relative to W+C+A from $+9.33\%$ to $+4.40\%$ or $+6.76\%$, improving
3 and 2 datasets, respectively (Table~\ref{tab:ablation_teachers}).
C and A are also complementary: C+A's $+10.22\%$ penalty is below
C's $+24.76\%$ and A's $+15.86\%$.
Fig.~\ref{fig:decoded_motion} shows accurate BasketballDrive alignment with
fewer motion bits than the shown baselines.
In Fig.~\ref{fig:teacher_failure_cases}, fusion corrects W's large-displacement
error in Kimono1, reducing crop MAE
from $34.73$ to $7.37$.
In BQTerrace, W improves fine alignment under small motion, reducing
C+A's crop MAE from $9.50$ to $4.32$ after fusion.
All subsets decode in $16.9$--$17.3$~ms/frame, since tracking runs only at the encoder.
Relative to W+C+A, C+A, W+A, and W+C incur maximum per-sequence BD-rate penalties
of $+13.52\%$, $+14.46\%$, and $+4.79\%$, respectively, across the three datasets.
Adding the missing estimator costs $1836.2$, $529.2$, and $1429.8$~ms/frame, respectively.

\paragraph{Preserving accurate coarse motion.}
Changing the $8\times$ grid to $4\times$ raises BD-rate
by $13.80\%$ and decoding time from $17.3$ to $18.9$~ms/frame.
Although encoder-side selection yields higher-quality flow on the $4\times$ grid,
its smaller spatial regions require a larger motion latent and retain more
noise in the flow displacements.
The resulting increase in motion bitrate outweighs the flow-quality gains,
leading to worse RD performance than the $8\times$ grid.
Replacing native-pool selection with block-mean/bilinear downsampling and equal
estimator averaging costs $6.49\%$/$6.34\%$.
Bilinear/bicubic upsampling costs $12.50\%$/$14.03\%$ over Nearest Neighbor.
These interventions support retaining selected displacements on the trained coarse grid.

\paragraph{Encoder and decoder refinement.}
Bypassing LRR raises average BD-rate by $4.41\%$, with penalties on all five datasets
(Table~\ref{tab:ablations}).
LRR adapts selected flows and masks to RD before quantization.
Disabling DMVR with LRR retained costs $3.38\%$--$6.43\%$ (mean $4.52\%$),
showing that correction remains beneficial after quantization.
DMVR complements encoder refinement at only 6.79~kMACs/pixel
(3.12\% overhead), without side information or denser motion coding.

\paragraph{Frame codec adaptation.}
Bypassing prediction enhancement and feeding warped references to official pretrained
DCVC-RT~\cite{jia2025towards}, with per-frame feature resets, incurs a
$144.27\%$ average BD-rate penalty.
This supports adapting the prediction and frame-coding path to RA so that alignment
provides useful coding context.

\paragraph{Consistency-based RD training.}
Removing consistency initialization (Sec.~\ref{sec:training}) costs
$12.15\%$--$17.51\%$ BD-rate (mean $15.37\%$).
Direct end-to-end RD optimization without the staged schedule incurs
$21.23\%$--$28.61\%$ penalties (mean $24.26\%$), larger on all five datasets.
Both comparisons favor learning to preserve fused flows and masks before jointly
adapting motion and frame coding, supporting the staged route from accurate
guidance to compression gains that remain consistent across the evaluated datasets.
\par\endgroup

\section{Conclusion}
\label{sec:conclusion}

In this paper, we propose RT-B, which combines tracking and native-pool fusion
for accurate coarse motion guidance and efficient random-access decoding.
Learnable DMVR further corrects alignment errors in the decoded motion without additional side information.
Consistency-based staged RD training stabilizes motion learning.
On 1080p datasets, RT-B achieves $-2.74\%$ average YUV-PSNR BD-rate versus VTM-17.0 RA using complete encoded bitstreams.{}
It decodes at 57.68~FPS with
224.4~kMACs/pixel inter-frame complexity.
Despite these promising results, our model has limitations.
Multiple motion estimators incur substantial encoding cost, and inference speed
is not yet fully optimized for resource-constrained edge devices with less
powerful GPUs or NPUs.
Future work will explore distillation to reduce encoder cost and inference
optimization for edge deployment while preserving motion accuracy and RD efficiency.

\section*{LLM Usage Statement}

OpenAI Codex assisted with literature search, manuscript drafting and revision,
LaTeX formatting, editing reporting scripts, and checking reported results against
experimental records. Writing assistance included the performance analysis,
ablation discussion, and conclusion. The authors retain full responsibility for
the manuscript, including its scientific claims, results, and references.

\clearpage
\appendix
\setcounter{table}{0}
\setcounter{figure}{0}
\renewcommand{\thetable}{S\arabic{table}}
\renewcommand{\thefigure}{S\arabic{figure}}
\renewcommand{\theHtable}{supp.\arabic{table}}
\renewcommand{\theHfigure}{supp.\arabic{figure}}
\section{Additional High-Resolution Experiments}
\label{sec:additional-details}

This appendix reports the high-resolution evaluations separately from the five datasets in the main paper.
All supplementary tables and RD curves report YUV-PSNR, computed as $(6\,\mathrm{PSNR}_Y+\mathrm{PSNR}_U+\mathrm{PSNR}_V)/8$.
RT-B rates include complete encoded bitstreams, including 1442 header bytes per clip.

\subsection{AOM A1}
We use the eight AOM CTC v2.0 A1 sequences~\cite{aomctcv2} at their native $3840\times2160$ resolution, including the official corrected PierSeaSide v2 source.
Ten-bit YUV420 samples are converted to eight bits by right-shifting by two, without spatial resizing.
Every method receives only frames $0$--$96$, with intra anchors at frames 0, 32, 64, and 96.
Other neural codecs follow their official evaluation pipelines.
Distortion is measured against the source frames.
VTM-17.0 RA and LDB use QPs $\{24,28,32,36,40\}$ with GOP32 and GOP8, respectively, and intra period 32.

\begin{table}[t]
    \centering
    \caption{\textbf{AOM A1 YUV-PSNR BD-rate (\%) relative to VTM-17.0 RA.}
    Each operating point averages all eight 97-frame sequences; RT-B uses complete-bitstream rates.}
    \label{tab:supp-a1}
    \small
    \setlength{\tabcolsep}{3pt}
    \begin{tabular*}{\linewidth}{@{\extracolsep{\fill}}lr@{}}
\toprule
Method & YUV-PSNR BD-rate (\%) \\
\midrule
VTM-17.0 RA & 0.00 \\
VTM-17.0 LDB & +45.38 \\
DCVC-RT & +56.18 \\
DCVC-FM & +50.28 \\
DCVC-B & +102.46 \\
BRHVC & +77.05 \\
B-CANF & +218.19 \\
\midrule
\textbf{Ours} & +11.45 \\
\bottomrule
\end{tabular*}
\par\smallskip
\parbox{\linewidth}{\scriptsize AOM A1: DCVC-B/BRHVC use official interpolated index 56 (0--63) for I/B frames at the highest-rate point to avoid NaNs.}

\end{table}

\begin{figure}[t]
    \centering
    \includegraphics[width=\linewidth]{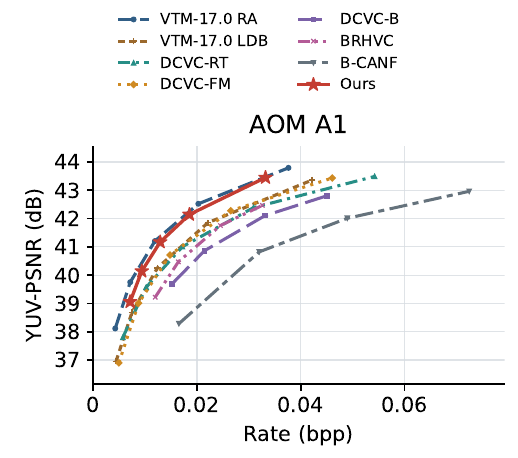}
    \caption{\textbf{AOM A1 YUV-PSNR RD curves.} Points average the first 97 frames of each of the eight native-resolution sequences, with equal sequence weights. Stars denote RT-B complete-bitstream rates.}
    \label{fig:supp-a1}
\end{figure}

\begin{figure*}[t]
    \centering
    \includegraphics[width=\textwidth]{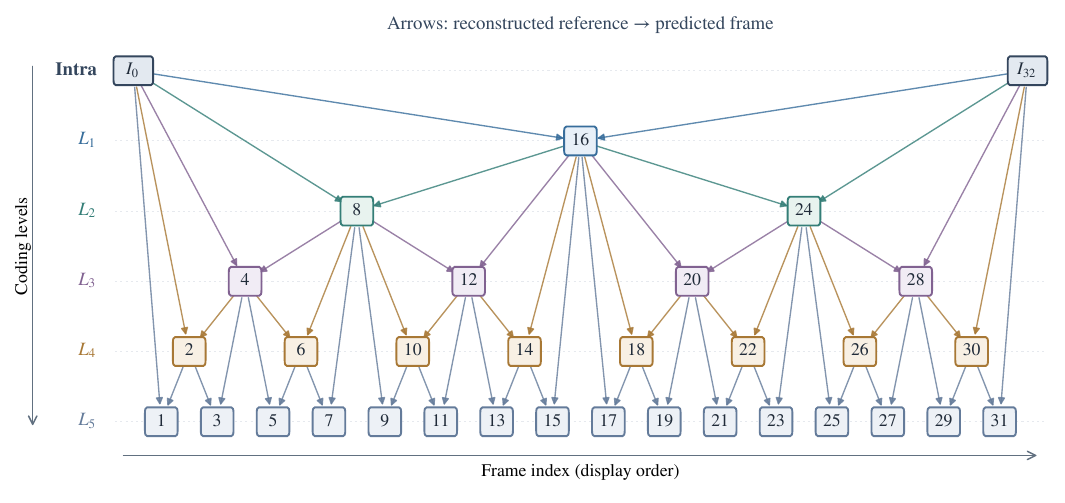}
    \caption{\textbf{RT-B reference structure for one GOP32 interval.}
    Nodes show display indices, and arrows point from reconstructed references to the frame they predict.
    Intra anchors bound five temporal levels; frames are coded from top to bottom and from left to right within each level.}
    \label{fig:supp-reference-structure}
\end{figure*}

\paragraph{Memory-bounded motion estimation.}
Feeding full-resolution 4K frames directly to the motion estimators causes GPU out-of-memory (OOM) errors in our setup.
We therefore process three full-height overlapping windows at source coordinates
$[0,2560)$, $[640,3200)$, and $[1280,3840)$.
Adjacent windows overlap by 1920 source pixels (75\% of a window's width), preserving a broad spatial context without splitting the temporal input.
CoWTracker, AllTracker, and WAFT operate at $1/4$, $1/2$, and full spatial resolution, respectively, within each window.
In overlapping regions, candidate flows are merged by selecting the smaller RGB L1 warp error.
Only motion estimation uses these windows; the compression network and decoder process full-resolution frames.
Other neural codecs are evaluated directly at full resolution; only actual CUDA out-of-memory failures are classified as OOM.

\paragraph{Rate points and numerical stability.}
At the highest-rate point on AOM A1, DCVC-B and BRHVC use their official 64-level interpolated quantization interface with index 56 for both I and B frames.
This avoids the NaNs observed at the original highest-rate setting.
The other three operating points retain their official settings, and the modified fourth point is used consistently for all eight sequences.
It is a numerical-stability adjustment, not an OOM result.

\paragraph{VTM evaluation protocol.}
The VTM-17.0 baselines in the main paper and this appendix use \texttt{encoder\_randomaccess\_vtm.cfg} for RA and \texttt{encoder\_lowdelay\_vtm.cfg} for LDB.
We retain their reference lists and picture-level QP offsets and disable rate control.
RA uses hierarchical GOP32; LDB uses an eight-picture configuration cycle of B slices with past-only references.
Both use intra period 32 and CRA refresh (\texttt{DecodingRefreshType=1}), giving intra pictures at 0, 32, 64, and 96.
Inputs are 8-bit YUV420, with 10-bit internal coding precision.
Each input is physically truncated to 97 frames.
Each encoder runs on one CPU core with AVX2; independent sequence/QP jobs run in parallel.

\paragraph{VTM measurement and validation.}
We compute $\mathrm{bpp}=\sum_{t=0}^{96} b_t/(97WH)$, where $b_t$ is the coded-picture bit count reported by the encoder and $W,H$ are the source dimensions.
Each bitstream is independently decoded, and all 97 output pictures and their component PSNRs are checked against the encoder log.
For this check, the 8-bit source is scaled by four and compared with the 10-bit reconstruction using a peak value of 1020, matching VTM's input-bit-depth convention.
Frame-level YUV-PSNR is averaged over the 97 frames, followed by equal weighting of sequences within each dataset.

\paragraph{Results.}
Table~\ref{tab:supp-a1} and Fig.~\ref{fig:supp-a1} report the complete curves.
RT-B obtains a YUV-PSNR BD-rate of $+11.45\%$ relative to VTM-17.0 RA.
BD-rate uses PCHIP on dataset-mean curves over the common quality range, with no extrapolation.
All intra/inter and motion bits are included. RT-B and DCVC-RT use complete bitstream sizes, the other neural codecs use entropy estimates, and VTM uses coded frame bits.

\section{Hierarchical Reference Structure}
\label{sec:supp-reference-structure}

RT-B uses the dyadic GOP32 structure in Fig.~\ref{fig:supp-reference-structure}.
Each midpoint $t=(a+b)/2$ is predicted from the reconstructed endpoints $\hat{x}_a$ and $\hat{x}_b$ of its interval.
Coding proceeds from coarse to fine temporal levels, left to right within each level, ensuring that both references are available before reconstruction.

For the 97-frame evaluation, the same structure repeats over $[0,32]$, $[32,64]$, and $[64,96]$, with intra anchors at frames 0, 32, 64, and 96.
Shared boundary anchors are coded only once.
The arrows denote frame-prediction dependencies.
Motion payload decoding remains independent of these references, and encoder-side intermediate frames do not add decoder reference dependencies.

\twocolumn[{%
\begin{minipage}{\textwidth}
\section{Refinement Network Architectures}
\label{sec:supp-refinement}
\subsection{Learnable DMVR}
\label{sec:supp-dmvr}
\centering
\includegraphics[width=\textwidth]{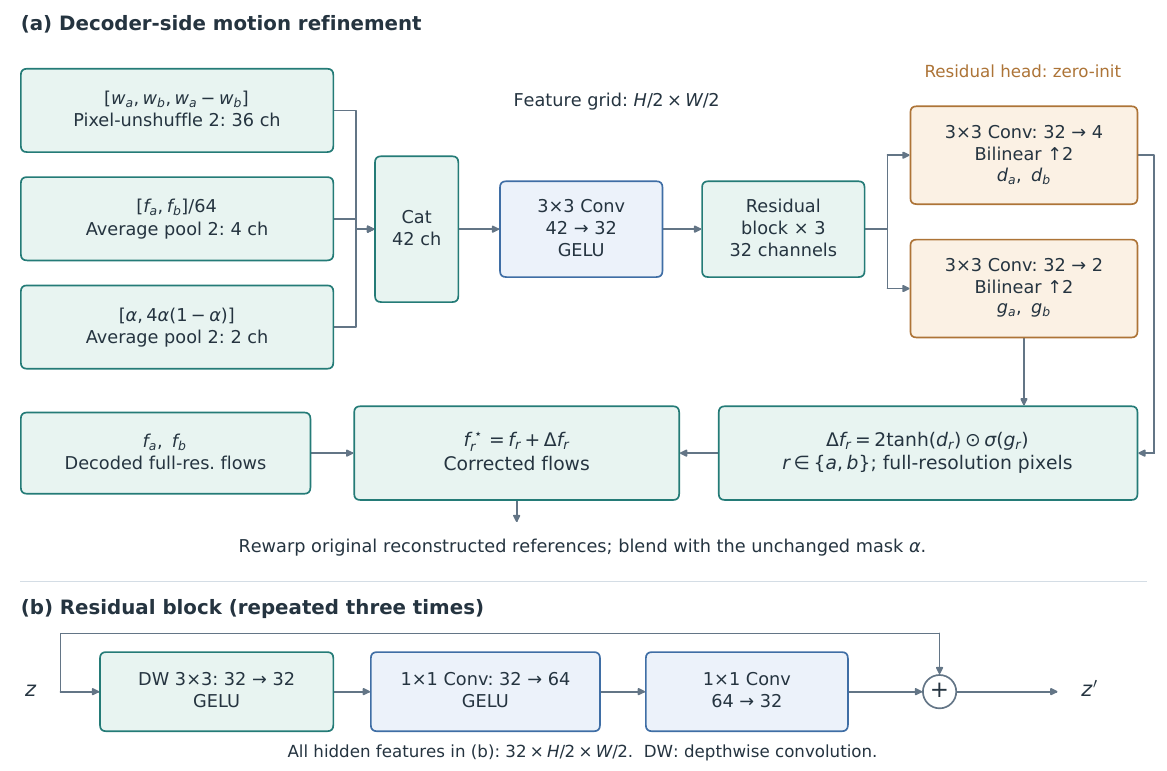}
\captionsetup{hypcap=false}
\captionof{figure}{\textbf{Learnable DMVR architecture.}
(a) Reference warps, decoded flows, and mask features produce gated flow corrections.
(b) The width-32 residual block.
$H,W$ denote padded frame dimensions; batch dimensions are omitted.}
\label{fig:supp-dmvr-architecture}
\end{minipage}
\vspace{12pt}
}]

Figure~\ref{fig:supp-dmvr-architecture} details the decoder-side refiner.
Its inputs are the decoded full-resolution flows $f_a,f_b$, the decoded blending mask $\alpha$, and reference warps $w_r=\mathcal W(\hat x_r,f_r)$ for $r\in\{a,b\}$.
The nine RGB channels $[w_a,w_b,w_a-w_b]$ become 36 channels through factor-two pixel unshuffle.
Average pooling reduces the four normalized flow channels and two mask-derived channels to the same $H/2\times W/2$ grid, giving 42 channels in total.

Flow features are normalized by 64; the ambiguity term $4\alpha(1-\alpha)$ is largest when the two references receive equal blending weights.

\newpage
A $3\times3$ convolution and GELU feed three width-32 residual blocks.
Separate $3\times3$ heads predict four residual channels and two scalar gate logits, which are bilinearly upsampled before applying $\tanh$ and sigmoid.
Each gate modulates both displacement components for one reference.
The update $\Delta f_r=2\tanh(d_r)\odot\sigma(g_r)$ bounds each component to two full-resolution pixels.
At initialization, the residual head is zero and the gate head has zero weights and bias $-2$, so the initial flow correction is zero.

The corrected flows resample the original reconstructed references, and the decoded mask blends the resulting warps without modification.
The module uses no current source frame and requires no additional side information.

\twocolumn[{%
\begin{minipage}{\textwidth}
\subsection{Encoder-Side LRR}
\label{sec:supp-lrr}
\centering
\includegraphics[width=\textwidth]{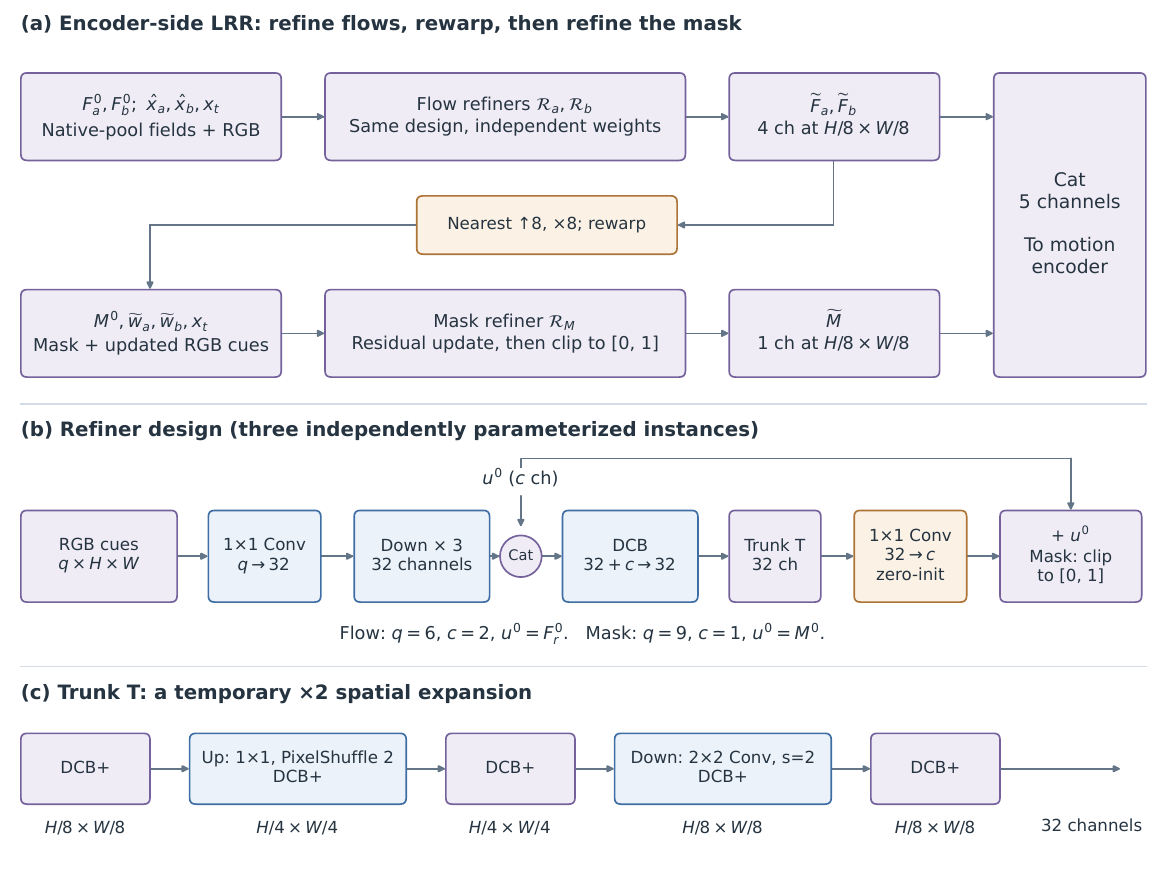}
\captionsetup{hypcap=false}
\captionof{figure}{\textbf{Encoder-side low-resolution refinement (LRR).}
(a) Flow and mask branches.
(b) Their common architecture with independent parameters.
(c) The refinement trunk, including its temporary spatial expansion.
Cat denotes channel concatenation; DCB and DCB+ are defined below.}
\label{fig:supp-lrr-architecture}
\end{minipage}
\vspace{12pt}
}]

Figure~\ref{fig:supp-lrr-architecture} expands the encoder-only LRR module.
The two flow refiners have independent weights and use six-channel cues $[w_r^0,x_t]$.
After flow refinement, the reconstructed references are warped again to form the mask refiner's nine-channel cues $[\widetilde w_a,\widetilde w_b,x_t]$.

Each cue branch applies a $1\times1$ projection and three Down blocks to obtain 32 channels at $H/8\times W/8$.
These features are concatenated with the initial coarse field: two channels for flow or one for the mask.
A DCB projects the concatenation to 32 channels.
Trunk T briefly expands features to $H/4\times W/4$ and returns them to the coarse grid.
A zero-initialized $1\times1$ head predicts an additive residual; only the updated mask is clipped to $[0,1]$.

\paragraph{Building blocks.}
DCB has two residual branches: a $1\times1$--WSiLU--depthwise $3\times3$--$1\times1$ spatial branch, followed by a channel branch that expands 32 channels to 128, applies WSiLU, adds two equal channel groups, and projects the resulting 64 channels to 32.
Here, $\operatorname{WSiLU}(z)=z\,\sigma(4z)$; a $1\times1$ input adapter is used when channel counts differ.
DCB+ adds an extra outer identity connection.
Down uses a stride-two $2\times2$ convolution followed by DCB+.
Up uses a $1\times1$ convolution from 32 to 128 channels, factor-two pixel shuffle, and DCB+.

\end{document}